\documentclass[conference]{IEEEtran}
\IEEEoverridecommandlockouts
\usepackage{cite}
\usepackage{amsmath,amssymb,amsfonts}
\usepackage{algorithmic}
\usepackage{graphicx}
\usepackage{textcomp}
\usepackage{xcolor}
\usepackage{booktabs}
\usepackage{multirow}
\usepackage{url}
\def\BibTeX{{\rm B\kern-.05em{\sc i\kern-.025em b}\kern-.08em
    T\kern-.1667em\lower.7ex\hbox{E}\kern-.125emX}}

\begin{document}

\title{
Graph-Informed MLPs: Exploring the Utility–Verifiability Trade-off in Graph Learning
}

\author{
    \IEEEauthorblockN{
        Qinwen Ge, Ping He, Anne Tumlin, Soheil Kolouri, 
        Taylor Johnson, Tyler Derr
    }
    \IEEEauthorblockA{
        \textit{Vanderbilt University}\\
        Nashville, TN, USA\\
        \{qinwen.ge, ping.he, anne.m.tumlin, soheil.kolouri,\\
        taylor.johnson, tyler.derr\}@vanderbilt.edu
    }
}

\maketitle

\begin{abstract}

Many real-world systems, including power grids, autonomous networks, and cybersecurity infrastructures, are inherently relational, making graph-structured representations more informative than treating entities as independent feature vectors. Graph neural networks (GNNs) exploit these relationships to improve predictive utility, but their message-passing operations introduce dependencies that make formal verification computationally expensive or even infeasible. Conversely, conventional multilayer perceptrons (MLPs) are generally easier to verify but sacrifice predictive utility by ignoring graph structure. This creates a fundamental trade-off between predictive utility and practical verifiability. In this work, we investigate whether graph-informed MLPs can provide a favorable balance by retaining relational information without requiring message passing in the learned prediction architecture. We examine two complementary approaches originally developed for scalable graph learning: (i) GNN-to-MLP knowledge distillation, which transfers graph-informed knowledge through training, and (ii) graph feature precomputation, which decouples graph aggregation from learned nonlinear transformations. For the latter, we develop an exact projection-composition formulation that enables formal verification against perturbations of the original node features rather than treating precomputed representations as independent inputs. Using CORA, we systematically evaluate predictive utility, certified robustness, and verification efficiency across five graph-learning benchmarks under different feature-perturbation scopes. Our results show that graph feature precomputation can substantially improve predictive utility while retaining efficient verification under localized perturbations. On CiteSeer, for example, SIGN achieves 71.8\% accuracy with a 96.0\% certified rate, compared with 55.2\% accuracy for a conventional MLP.
However, knowledge distillation provides substantial predictive improvements on four of the five benchmarks but yields lower certified rates than conventional MLPs at $\varepsilon=0.01$, while all-node perturbations reveal significant verification challenges for SIGN arising from input dimensionality.
These findings highlight graph-informed MLPs as a promising direction for balancing predictive utility and formal verification cost, while demonstrating that the benefits depend on how relational information is incorporated and the perturbations being verified. Our code is available at~\url{https://github.com/GeoBrownMotion/sign}.
\end{abstract}


\section{Introduction}
\label{sec:intro}

Graph neural networks (GNNs) have become a widely used approach to learning from relational data, including molecular graphs, citation networks, and biological interaction networks~\cite{wu2020comprehensive,gilmer2017neural,kipf2016semi,zitnik2018modeling}. By combining node features with information from graph structure, GNNs can capture dependencies that feature-only models may miss~\cite{hamilton2017inductive,zhang2021graph}. For applications in which reliability matters, however, predictive performance alone is not sufficient. Formal verification provides a complementary form of assurance by asking whether a model's prediction can be guaranteed to remain unchanged under a specified set of input perturbations, rather than relying solely on robustness observed for sampled perturbations\cite{katz2017reluplex,zugner2019certifiable}.

This assurance is particularly challenging for message-passing GNNs~\cite{ladner2024formal,hojny2024verifying}. In models such as graph convolutional networks (GCNs), node representations are repeatedly updated using neighboring features. Consequently,
input uncertainty may propagate across the graph through successive aggregation layers,
increasing the cost and difficulty of computing sound bounds on model outputs~\cite{ladner2024formal}. A multilayer perceptron (MLP), by contrast, operates directly on input features without graph aggregation and is generally simpler to verify, but may sacrifice predictive utility by ignoring relational information~\cite{zhang2021graph}. This contrast motivates a central question: 

\noindent \emph{Can graph-informed predictive utility be retained while keeping formal verification closer to the tractability of an MLP?}

We investigate two complementary approaches to this utility--verifiability trade-off. The first is \emph{knowledge distillation}, in which a graph-aware teacher provides training signals to a structure-agnostic MLP student. The student does not require graph message passing at inference time, so its verification follows the standard feed-forward setting. This approach asks how much of a GNN's predictive benefit can be transferred through supervision alone, without retaining graph operations in the student architecture. Importantly, the teacher need not itself be restricted to an easily verifiable model, since certification concerns the resulting student.

The second approach uses \emph{graph feature precomputation}, following the SIGN architecture~\cite{frasca2020sign}. Instead of performing message passing within successive neural network layers, SIGN constructs graph-transformed features before applying an MLP. We study a family of feature operators that capture neighborhood mixing, diffusion, and higher-order graph structure. Unlike distillation, this approach preserves an explicit dependence on graph-derived features. To certify robustness with respect to perturbations of the \emph{original} node features, rather than treating the precomputed representation as independent input, we incorporate the fixed graph-feature transformation into the network passed to the verifier. This yields a feed-forward verification formulation for fixed graph structure, although its cost can still depend on the scope and dimensionality of the raw-feature perturbations.

We evaluate these two approaches alongside standard MLP and GCN models using CORA~\cite{ladner2024formal}. Our study considers both predictive utility and formal verification outcomes, including certified rates and verification runtime. On node-classification tasks, we distinguish perturbations affecting features across the graph from those confined to a target node; we also examine structural perturbation verification for GCNs where supported. Parameter-matched MLP baselines help assess whether gains from precomputed graph features can be explained by model capacity alone. Our current benchmarks span graph and node classification on ENZYMES, MalNet-Tiny, CiteSeer, ogbn-products, and PPI, providing settings with different feature dimensions, graph sizes, and output specifications.

This work makes the following contributions:
\begin{itemize}
    \item We investigate two complementary routes toward graph-informed but verification-friendly prediction: transferring graph-based knowledge into an MLP through distillation, and exposing precomputed graph features to an MLP through SIGN. We analyze both within a common utility--verifiability framework.
    \item We formulate verification of SIGN-style models against perturbations of raw node features by composing the fixed graph-feature projection with the downstream MLP, rather than certifying only in the precomputed graph-transformed feature space.
    \item We demonstrate that GNN-to-MLP knowledge distillation substantially enhances predictive utility without requiring message passing at inference time and characterize its utility–verifiability trade-off through formal certification.
    \item We compare predictive utility, certified robustness, and verification cost across model families, feature-perturbation scopes, and graph-learning benchmarks, using parameter-matched controls and documenting regimes in which certification becomes difficult or infeasible.
\end{itemize}
The remainder of this paper is organized as follows.
Section~\ref{sec:preliminaries} introduces the background
on graph learning models and formulates the verification
problem. Section~\ref{sec:method} presents our two
approaches, knowledge distillation and graph feature
precomputation, together with the verification
construction. Section~\ref{sec:experiment} describes the
experimental setup, and Section~\ref{sec:results}
presents the findings. Section~\ref{sec:related}
discusses related work, and Section~\ref{sec:conclusion}
concludes the paper.

\section{Preliminaries}
\label{sec:preliminaries}

\subsection{Background on Graph Learning Models}

Let $G = (V, E)$ with $|V| = N$ and node feature matrix $X \in \mathbb{R}^{N \times d}$. Let $\hat{A} = \tilde{D}^{-1/2}(A + I)\tilde{D}^{-1/2}$ denote the symmetric GCN-normalised adjacency with self-loops, and let $\sigma$ be the activation. We compare four families.

\paragraph{MLP} A per-node feed-forward network $f_\text{MLP}(x_i) = W_L\,\sigma(\cdots\sigma(W_1 x_i + b_1)\cdots) + b_L$ that ignores the graph entirely. This is the easy-to-verify baseline. MLP-KD retains the same feed-forward architecture but incorporates graph-informed knowledge through distillation from a GCN teacher, as detailed in Section~\ref{sec:method:kd}.

\paragraph{GCN~\cite{kipf2016semi}} A standard message-passing network,
\begin{equation*}
    H^{(\ell+1)} = \sigma\!\left(\hat{A}\,H^{(\ell)}\,W^{(\ell)}\right),\qquad H^{(0)} = X.
\label{eq:gcn}
\end{equation*}
At inference time the verifier must propagate uncertainty through every $\hat{A}\,H^{(\ell)}$, coupling perturbations across all neighbours.

\paragraph{SIGN~\cite{frasca2020sign}} A SIGN$(p,s,t)$ model precomputes a fixed bank of operator-transformed features $\{\Phi_k X\}_{k=0}^{K}$ where each $\Phi_k$ is a graph operator, concatenates them, and applies an MLP:
\begin{equation*}
    z_i = \mathrm{concat}\!\left(\Phi_0 X,\,\Phi_1 X,\,\ldots,\,\Phi_K X\right)_i,~ f_\text{SIGN}(z_i) = \mathrm{MLP}(z_i).
\label{eq:sign}
\end{equation*}
Critically, $\{\Phi_k X\}$ are computed once during preprocessing and stored as features. At inference time the model is a static composition of linear layers and elementwise activations; the graph never appears in the forward pass.

\begin{figure*}[!t]
  \centering
  \includegraphics[width=\textwidth]{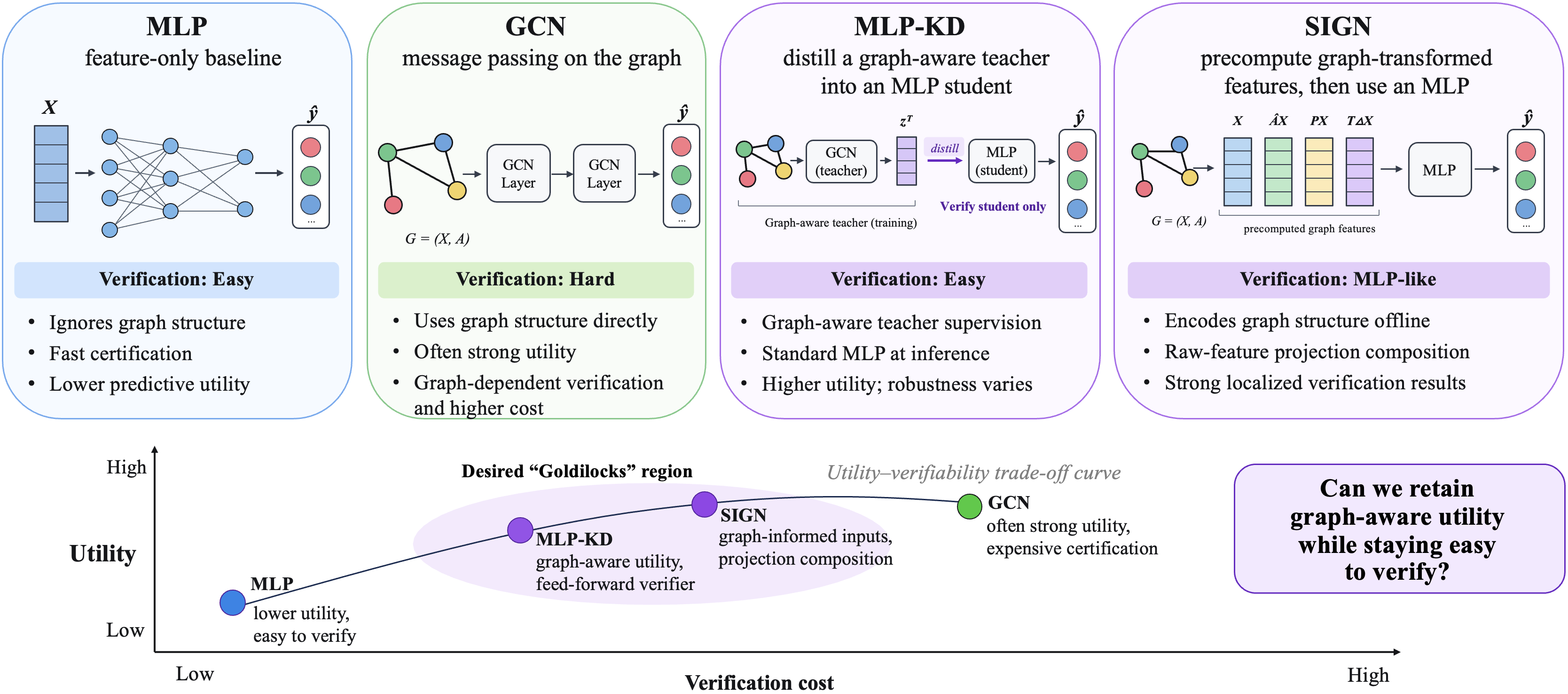}
  \caption{
  Overview of the utility–verifiability trade-off in graph learning. MLPs are easier to verify but ignore graph structure, while GCNs offer graph-aware predictions at higher verification cost. We investigate two complementary approaches, MLP-KD and SIGN, to balance predictive utility and formal verifiability through knowledge distillation and graph feature precomputation.
  }
  \label{fig:overview}
\end{figure*}

\subsection{Problem Statement}
\label{sec:problem}
We formulate formal verification as certifying prediction stability under admissible perturbations, defining the verification objective, feature and structural perturbation models, and multi-label specifications.

\paragraph{Verification objective}
Given a graph $G=(V,E)$ with node features
$X\in\mathbb{R}^{N\times d}$, consider a trained
graph learning model $f_\theta$ and its output
logits $y=f_\theta(G,X)$ for a target prediction.
The target may correspond to an individual node
or an entire graph. Our objective is to determine
whether the prediction remains unchanged for all
inputs within a specified perturbation set
$\mathcal{U}(G,X)$.

For single-label classification, let
$c^*=\arg\max_c y_c$ denote the predicted class.
We seek to certify that
\begin{equation*}
f_\theta(G',X')_{c^*}
-
f_\theta(G',X')_c
\geq 0,
\quad \forall c\neq c^*,
\label{eq:verification_spec}
\end{equation*}
for every $(G',X')\in\mathcal{U}(G,X)$.
We use the reachability-based verification
framework CORA~\cite{ladner2024formal} to check
these specifications.

\paragraph{Feature perturbations}
We consider two $\ell_\infty$ feature-perturbation
threat models under fixed graph structure.

\begin{itemize}
    \item \textit{All-node perturbation:}
Every node feature may be perturbed within
an $\varepsilon$-bounded region. Specifically,
$X'=X+\Delta$, where
$\|\Delta\|_\infty\leq\varepsilon$.
This introduces up to $Nd$ independent
perturbation dimensions.

    \item \textit{Target-node-only perturbation:}
For node classification, only the features of
the target node $i$ may be perturbed, while
all other nodes retain their original features.
Formally, $\|\Delta_{i,:}\|_\infty\leq\varepsilon$
and $\Delta_{j,:}=0$ for all $j\neq i$.
This restricts uncertainty to $d$ feature
dimensions and enables comparison under
a localized perturbation scope.

\end{itemize}
\paragraph{Structural perturbations}
We additionally consider uncertainty in graph
connectivity while holding node features fixed.
Given a selected set of uncertain edges
$S\subseteq V\times V$, possible graph
realizations $G'=(V,E')$ differ from the
original graph only on edges in $S$, i.e.,
$E'\triangle E\subseteq S$.
The selection of uncertain edges and any
connectivity constraints are specified in the
experimental protocol. We evaluate structural
verification for GCNs, for which CORA supports
uncertainty in graph connectivity.

\paragraph{Multi-label specifications}
For multi-label classification, we instead
certify preservation of the predicted binary
label assignment. Let $\mathcal{P}$ and
$\mathcal{N}$ denote the sets of outputs
predicted positive and negative, respectively.
The specification requires
\begin{equation*}
\bigwedge_{r\in\mathcal{P}} y'_r\geq 0
\quad\wedge\quad
\bigwedge_{r\in\mathcal{N}} y'_r\leq 0,
\label{eq:multilabel_spec}
\end{equation*}
for all admissible perturbed inputs, where
$y'=f_\theta(G',X')$.
\section{Method} 
\label{sec:method} 

We investigate two complementary approaches to balancing
predictive utility and formal verifiability in graph learning.
The first transfers knowledge from a graph-aware teacher
to a feature-only MLP student through knowledge distillation,
allowing the resulting student to be verified as a standard
feed-forward network. The second incorporates graph
structure through precomputed feature transformations,
following the SIGN architecture, without requiring
message passing within the prediction network.

We first describe the knowledge distillation approach,
followed by SIGN-based graph feature precomputation.
Finally, we present the projection-composition technique
for verifying SIGN against perturbations of the original
node features.

\subsection{Knowledge Distillation for Verifiable Graph Learning}
\label{sec:method:kd}

Knowledge distillation offers one approach to retaining graph-informed
supervision without retaining message passing in the model to be verified.
Following the graph-less learning paradigm~\cite{zhang2021graph}, we
train a graph-aware teacher $f_{\mathrm{T}}(G,X)$ and transfer its
predictions to a feature-only MLP student $f_{\mathrm{S}}(X)$. In our
current setup, the teacher is a supervised GCN and the student uses the
same architecture as the MLP baseline. For node classification, the
student predicts from the target node's features $x_i$; for graph
classification, it uses the baseline MLP's graph-level readout without
graph convolution. Graph structure therefore informs the student through
training targets, rather than through message passing at inference time.

Let $\mathbf{t}_u$ and $\mathbf{s}_u$ denote the teacher and student
logits for a training instance $u$, representing a node or a graph as
appropriate. For a single-label task, their temperature-scaled class
probabilities are
\begin{equation*}
\mathbf{p}_{\mathrm{T},u}^{(T)}
=\operatorname{softmax}(\mathbf{t}_u/T),\qquad
\mathbf{p}_{\mathrm{S},u}^{(T)}
=\operatorname{softmax}(\mathbf{s}_u/T).
\end{equation*}
The student is trained with a combination of supervised learning and
teacher--student distillation:
\begin{equation*}
\mathcal{L}_{\mathrm{KD}}
=\lambda\,\mathcal{L}_{\mathrm{sup}}(\mathbf{s}_u,y_u)
+(1-\lambda)T^2\,
D_{\mathrm{KL}}\!\left(
\mathbf{p}_{\mathrm{T},u}^{(T)}\,
\middle\|\,
\mathbf{p}_{\mathrm{S},u}^{(T)}
\right),
\label{eq:kd_objective}
\end{equation*}
where $T>0$ controls the softness of the targets and
$\lambda\in[0,1]$ balances the ground-truth supervision against the
teacher's predictions. For single-label classification,
$\mathcal{L}_{\mathrm{sup}}$ is cross-entropy. For multi-label
classification, we use binary cross-entropy for the supervised term and
the corresponding per-label, sigmoid-based distillation objective.
Dataset-specific architectures and distillation hyperparameters are
described in Section~\ref{sec:experiment}.

After training, verification is applied only to the MLP student; the
teacher is not part of the certified computation. Thus the student
retains the verification structure of a feed-forward model regardless
of the teacher's graph architecture. Unlike the SIGN-based approach
introduced next, however, the student does not receive explicit
graph-transformed input features. 
This distinction allows us to investigate how graph-informed training signals improve predictive utility while preserving the verification simplicity of a feed-forward architecture.

\subsection{Graph Feature Precomputation with SIGN}

Following the original SIGN framework~\cite{frasca2020sign}, we construct an operator bank using powers of three graph operators: normalized adjacency, personalized PageRank (PPR), and triangle-induced adjacency.
Let $\hat{A} = \tilde{D}^{-1/2}(A+I)\tilde{D}^{-1/2}$ be the symmetric normalised adjacency (as above), let $\tilde{P} = \tilde{D}^{-1}(A+I)$ be the \emph{row-stochastic} random-walk transition matrix on the self-loop graph, and let $B \in \{0,1\}^{N \times N}$ be the binary adjacency without self-loops. Define the three base operators
\begin{align*}
    T_{\text{adj}} &= \hat{A}, \\
    T_{\text{ppr}} &= \alpha\,\bigl(I - (1-\alpha)\,\tilde{P}\bigr)^{-1},
        \qquad \alpha = 0.05, \\
    T_{\text{tri}} &= \mathrm{rownorm}\!\left(B \odot (B\,B)\right)
\end{align*}

\noindent where $\odot$ denotes the Hadamard product and $(B\,B)_{ij}$ counts the
common neighbours of nodes $i$ and $j$. The SIGN$(p,s,t)$ operator bank
collects powers of these:
\begin{equation*}
\begin{aligned}
\Phi^{(\text{adj})}_k &= T_{\text{adj}}^{k}, \quad k=0,\dots,p, \\
\Phi^{(\text{ppr})}_k &= T_{\text{ppr}}^{k}, \quad k=1,\dots,s, \\
\Phi^{(\text{tri})}_k &= T_{\text{tri}}^{k}, \quad k=1,\dots,t.
\end{aligned}
\end{equation*}
The full SIGN input concatenates all branches:
\begin{equation*}
z_i = \mathrm{concat}\Bigl(
  \{\Phi^{(\text{adj})}_k X\}_{k=0}^{p},\,
  \{\Phi^{(\text{ppr})}_k X\}_{k=1}^{s},\,
  \{\Phi^{(\text{tri})}_k X\}_{k=1}^{t}
\Bigr)_i
\end{equation*}

\noindent with total branch count $K{+}1 = p + s + t + 1$ (we exclude the empty
triple $(0,0,0)$). The triple controls a structured trade-off: $p$
captures local neighbourhood mixing, $s$ adds long-range diffusion via
personalised PageRank, and $t$ adds higher-order structural information
through triangle counts. In our experiments (Section~\ref{sec:experiment}),
we sweep all 124 admissible configurations to
empirically characterise this trade-off.

\subsection{Verification via Projection Composition} 
\label{sec:method:projection} 
CORA~\cite{ladner2024formal} certifies prediction stability by propagating an uncertainty set through the network layer by layer and checking that the lower bound on the predicted-class margin remains positive. To compare model families on equal footing, we require that every model is verified against perturbations of the raw feature matrix $X$, not the precomputed SIGN features $z$. Otherwise SIGN would have an unfair advantage from operating in a feature space the verifier cannot relate to MLP/GCN's input.
For node $i$, let $P_i \in \mathbb{R}^{(K+1)d \times Nd}$ be the linear map that selects the relevant rows of $\Phi_0 X, \dots, \Phi_K X$ stacked into the SIGN input vector $z_i$. Concretely, $P_i$ has block structure
\begin{equation*}
    P_i =
    \begin{bmatrix}
        I_d \otimes (e_i^\top \Phi_0) \\
        I_d \otimes (e_i^\top \Phi_1) \\
        \vdots \\
        I_d \otimes (e_i^\top \Phi_K)
    \end{bmatrix}
    \quad\text{so that}\quad
    z_i = P_i\,\mathrm{vec}(X),
    \label{eq:projection}
\end{equation*}
Letting $W_1,b_1$ denote the first linear layer
of the trained SIGN MLP, we fold $P_i$ into
that layer:
\begin{equation*}
W_1' = W_1 P_i, \qquad b_1' = b_1.
\end{equation*}
The verified network is then a standard MLP with first layer $(W_1', b_1')$ acting on $\mathrm{vec}(X) \in \mathbb{R}^{Nd}$, exactly the same input space as the GCN verifier sees. For graph classification (ENZYMES and MalNet-Tiny), the same construction is performed once per graph with global pooling absorbed into the final linear layer. This composition is mathematically lossless --- it does not change the function being verified --- but moves the projection step from preprocessing into the verifier's first weight matrix. The cost is a larger first layer: $W_1'$ has shape $\text{hidden} \times Nd$ rather than $\text{hidden} \times (K{+}1)d$. On CiteSeer with raw $d{=}3{,}703$ this yields a ${\sim}3$~GB matrix, which is why we fall back to PCA-reduced features for that dataset.

\section{Experiments}
\label{sec:experiment}

Our experiments investigate three research questions
concerning the trade-off between predictive utility
and formal verifiability in graph learning.\\

\noindent\textbf{RQ1: Predictive Utility.}
To what extent can knowledge distillation and
precomputed graph features recover the predictive
utility of message-passing GNNs?
We compare the clean predictive performance of
MLP-KD and SIGN against MLP and GCN baselines,
along with parameter-matched MLP controls, across
graph- and node-classification tasks.
\vspace{0.5ex}

\noindent\textbf{RQ2: Certified Robustness.}
How do the different model architectures compare
in certified robustness under varying perturbation
threat models?
We evaluate CORA-certified rates under all-node
and target-node-only feature perturbations, examining
how perturbation scope affects certification outcomes.
We additionally investigate structural perturbation
verification for GCNs where supported.
\vspace{0.5ex}

\noindent\textbf{RQ3: Verification Efficiency.}
How does formal verification cost vary across
model architectures and graph-learning settings?
We compare per-sample verification runtime and
analyze cases of numerical failure or computational
infeasibility, identifying conditions under which
graph-aware prediction becomes difficult to certify.\\

\begin{figure}[t]
    \centering
    \includegraphics[width=\columnwidth]{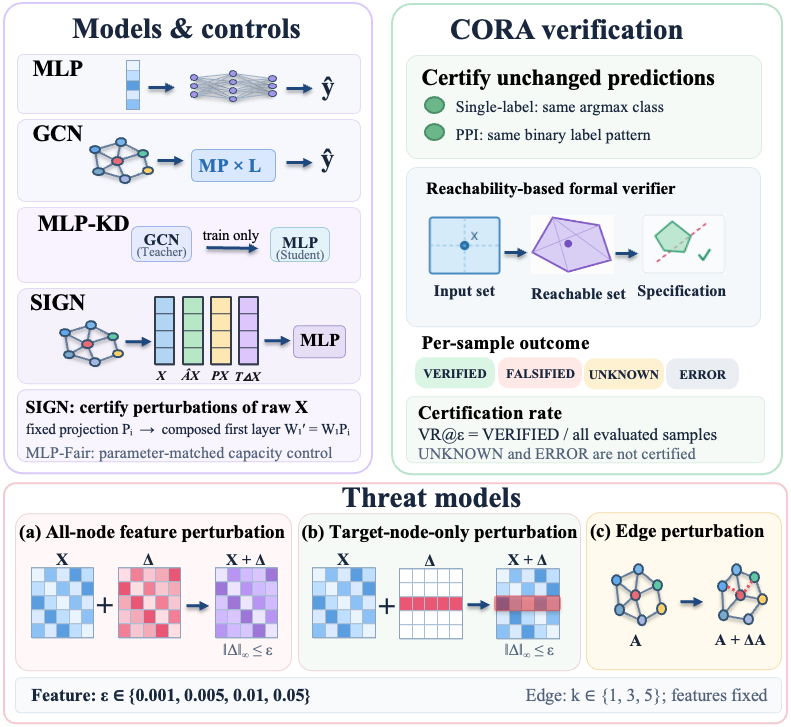}
    \vspace{-2.75ex}
    \caption{Overview of the experimental framework. We compare MLP, GCN, MLP-KD, and SIGN, with parameter-matched MLP controls, under all-node and target-node-only feature perturbations and GCN-only structural perturbations. CORA verifies prediction stability through reachability analysis, reporting certified robustness and verification outcomes. For SIGN, verification is performed against perturbations of the original node features through projection composition.}
    \label{fig:experiment_design}
    \vskip -1.75ex
\end{figure}

Together, these experiments characterize the
utility--verifiability trade-off of the two proposed
approaches across different graph-learning tasks
and verification settings. The overall experimental framework is summarized in Figure~\ref{fig:experiment_design}.

\begin{table}[!t]
\centering
\caption{Datasets used in this study. ENZYMES uses the standard validation
split; CiteSeer uses the public planetoid split with $120$ training nodes;
PPI uses one inductive validation graph for verification.}
\label{tab:datasets}
\footnotesize
\setlength{\tabcolsep}{1pt}
\begin{tabular}{lllrrr}
\toprule
Dataset & Classification Task & Labels & \#Nodes & \#Feat. & \#Graphs \\
\midrule
ENZYMES   & Graph (single-label) & $6$ classes & $2$--$126$/graph    & $21$    & $600$ \\
MalNet-Tiny   & Graph (single-label) & 5 classes  & $\le$5,000/graph & 5   & 5,000 \\
CiteSeer  & Node (single-label)  & $6$ classes & $3{,}327$           & $3{,}703$ & $1$ \\
ogbn-products & Node (single-label)  & 47 classes & 2,449,029                     & 100 & 1     \\
PPI       & Node (multi-label)   & $121$ binary & $3{,}230$/graph & $50$    & $24$ \\

\bottomrule
\end{tabular}
\vspace{-1ex}
\end{table}

\subsection{Datasets}

We evaluate graph-learning benchmarks spanning different prediction tasks, graph scales, and feature dimensionalities, as summarized in Table~\ref{tab:datasets}. ENZYMES and MalNet-Tiny involve graph-level classification, while CiteSeer, ogbn-products, and PPI involve node-level classification. These datasets allow us to examine the utility–verifiability trade-off under increasingly diverse graph structures and verification requirements.

\paragraph{ENZYMES~\cite{borgwardt2005protein}}
This is a graph-classification benchmark containing 600 protein structure graphs, each assigned to one of six enzyme classes. The graphs are relatively small, with 2–126 nodes and 21-dimensional node features. We use ENZYMES to study graph-level verification in a setting where perturbations can be applied across the complete graph.

\paragraph{MalNet-Tiny~\cite{freitas2020large}}
This dataset contains 5,000 Android application function-call graphs across five software categories, including benign and malicious applications. Each graph contains up to 5,000 nodes, making the dataset substantially larger than ENZYMES at the individual graph level. This benchmark extends our graph-classification experiments to a cybersecurity setting with larger graph structures.

\paragraph{CiteSeer~\cite{sen2008collective}}
A citation-network benchmark classified into six research topics. Each node is represented by a %3,703-
dimensional bag-of-words feature vector. To address the high dimensionality of projection-composed verification, we additionally consider a PCA-reduced variant with 32 features, fitted using only the training nodes. CiteSeer allows us to investigate how feature dimensionality and perturbation scope influence verification feasibility.

\paragraph{ogbn-products~\cite{hu2020open}}
This is a large-scale Amazon product co-purchasing network containing approximately 2.45 million nodes and 61.9 million edges. Each product has a 100-dimensional feature vector derived from its description, and the task is to predict one of 47 product categories. We include this benchmark to examine the utility–verifiability trade-off on a substantially larger transductive graph.

\paragraph{PPI~\cite{hamilton2017inductive}}
The protein–protein interaction (PPI) benchmark consists of 24 tissue-specific graphs, with 20 used for training, two for validation, and two for testing. Each protein has 50 features and 121 binary functional labels, forming an inductive multi-label node-classification task. We use PPI to investigate verification under multiple simultaneous output specifications and evaluate whether graph-informed models remain practical in this more demanding setting.

\subsection{Training Protocol}

All four model families are trained under a single protocol designed to
guarantee CORA-compatible architectures, match established conventions on
each benchmark, and keep the cross-family comparison controlled.
Elementwise nonlinearities are restricted to ReLU and $\tanh$, the
activations supported by CORA's set propagation: we use $\tanh$ on
ENZYMES and MalNet-Tiny, matching \cite{ladner2024formal}, and ReLU on CiteSeer, ogbn-products, and PPI in line with prevailing GNN practice, as summarized in Table~\ref{tab:hparams}. Batch normalisation, residualconnections, and post-output dropout are omitted, since the former lacks
verifier support and the latter two would confound the architectural
comparison this study seeks to isolate. Optimisation uses Adam throughout,
with validation-loss early stopping. Dataset-specific training hyperparameters are provided in Appendix~\ref{app:training}
(Table~\ref{tab:hparams}) for reproducibility; the PCA-$32$ variant of CiteSeer
inherits all settings from the raw version except the input dimension.

\paragraph{SIGN training}
SIGN is trained as an MLP over the precomputed feature bank
$z = \mathrm{concat}(\Phi_0 X,\dots,\Phi_K X)$, using the same
configuration as the MLP baseline on the corresponding dataset. Operator features are computed once during preprocessing and held fixed throughout training; gradients flow only through the downstream MLP. We report three representative SIGN configurations per dataset from the evaluated configurations, selected to illustrate predictive utility, certified robustness, and their trade-off. For node-classification tasks, the same configurations are evaluated under both feature-perturbation threat models to ensure consistent comparisons.

\paragraph{Parameter-Matched Baseline (MLP-Fair)}

To control for differences in model capacity, we construct
a parameter-matched MLP baseline for each SIGN configuration.
Specifically, we adjust the hidden width of the MLP while
preserving its original input dimension $d$ and depth, such
that its total parameter count approximately matches that
of the corresponding SIGN model. This comparison helps
distinguish improvements attributable to graph-derived
features from those arising simply from increased model
capacity.

\paragraph{Knowledge Distillation Implementation (MLP-KD)}
We implement the knowledge distillation approach described
in Section~\ref{sec:method:kd} using a supervised GCN as
the teacher and an MLP with the baseline architecture as
the student. We consider distillation temperatures
$T\in\{1,2,4,8,16\}$ and supervised loss weights
$\lambda\in\{0.1,0.3,0.5,0.7\}$.
Preliminary hyperparameter sweeps on ENZYMES select
$(\lambda,T)=(0.5,4)$, which we adopt across the
current experiments. For multi-label PPI, the supervised
and distillation losses use their corresponding binary
formulations. In all cases, only the trained MLP student
is passed to CORA for formal verification.

\paragraph{Reproducibility}

All experiments use a single fixed random seed and trained on an NVIDIA RTX~A5000 using PyTorch and PyTorch Geometric. Checkpoints are exported as layer-wise JSON for CORA.

\subsection{Verification Protocol}
We use CORA~\cite{ladner2024formal} as the back-end verifier in all
experiments. For each model and each $\varepsilon \in \{0.001, 0.005, 0.01, 0.05\}$
we construct the input zonotope, run CORA's set propagation, and check the
specification polytope. CORA returns
one of \textsc{Verified}, \textsc{Falsified}, or \textsc{Unknown} per
sample; runs that exceed memory or hit numerical instability are recorded
as \textsc{Error}. Self-loops are added before evaluation and the graph is
passed via \verb|options.nn.graph|; the input flattening order is
$\mathrm{vec}(X) = \mathrm{reshape}(X, [\,], 1)$ for $X \in \mathbb{R}^{N \times d}$.

For sample size, ENZYMES: all $120$ validation graphs; MalNet-Tiny: $200$ evaluation graphs; CiteSeer: $500$ test nodes (stratified by class); ogbn-products: $193$ evaluation nodes (GCN verification uses only $10$ nodes with smallest 3-hop neighborhoods due to computational cost); PPI: correctly predicted nodes from one
validation graph, using the first $200$ for all-node
perturbations and up to $500$ for target-node-only
perturbations (GCN target-node verification uses
$170$ nodes without correctness filtering due to
computational cost).

\paragraph{Edge perturbation}
We use CORA's native \verb|idx_pert_edges| mechanism with
$k \in \{1, 3, 5\}$ uncertain edges per graph and feature perturbation
disabled. The minimum spanning tree is preserved across all perturbations
to keep the graph connected; nodes whose subgraph is too small to permit
$k$ MST-preserving edge removals are skipped.

\subsection{Metrics}

For each dataset we report three families of measurements:
\begin{itemize} 
    \item \textbf{Clean utility and certified robustness}: a combined table reporting clean utility alongside CORA-certified rates at $\varepsilon \in \{0.001, 0.005, 0.01, 0.05\}$. Pairing the two on the same row makes the utility--verifiability trade-off directly readable per model. Verified rate is the fraction of samples returning Verified, computed over the full sample set including Falsified, Unknown, and Error cases; the Error count is reported separately when non-negligible, since high error rates indicate verifier saturation rather than model robustness.
    \item \textbf{Structural robustness}: CORA-certified rate under threat model (C). Reported for GCN only, since SIGN's operator features $\Phi_k X$ would require recomputation for every perturbed graph and MLP does not use the graph at all.
    \item \textbf{Empirical perturbation utility}: accuracy or F1 on iputs with random $\ell_\infty$ feature noise or $k$ random edge flips. Reported as a sanity check that the trained models are not trivially fooled by random perturbations; certified rate is the quantity of interest throughout.
\end{itemize}
\noindent
All verification tables include median per-sample wall-clock runtime (rt$_{\mathrm{med}}$), computed over successful CORA runs only.

\section{Result}
\label{sec:results}
\begin{figure*}[!t]
  \centering
  \includegraphics[width=\textwidth]{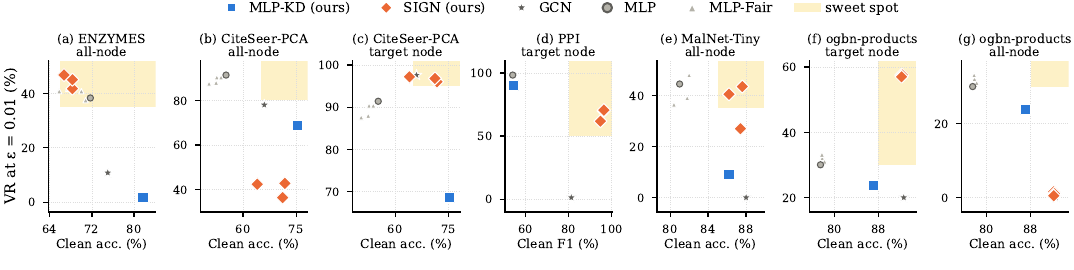}
  \vspace{-5ex}
  \caption{Utility vs.\ verifiability (certified rate at $\varepsilon=0.01$) across seven evaluation settings.
The shaded region indicates the sweet spot of competitive predictive utility and certified robustness. MLP-KD substantially improves predictive utility, while SIGN generally achieves a more favorable utility--verifiability balance under localized perturbations. GCN on ogbn-products is evaluated on the $10$ nodes with the smallest neighborhoods.}
  \label{fig:pareto}
  \vskip -2ex
\end{figure*}

\begin{figure}[t]
  \centering
  \includegraphics[width=0.85\columnwidth]{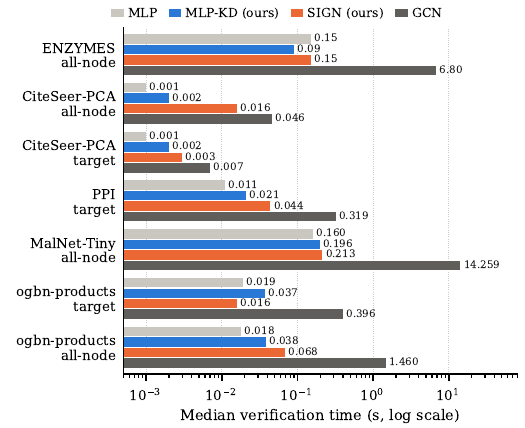}
  \vspace{-1ex}
  \caption{Median per-sample CORA verification runtime across model families and threat models (log scale). SIGN generally retains MLP-level efficiency while achieving substantial speedups over GCN, reaching approximately $67\times$ on MalNet-Tiny. Runtimes are measured over successful verification runs. For SIGN, we report the configuration with the highest clean predictive performance among the three representative configurations for each dataset.}
  \label{fig:runtime}
  \vspace{-2ex}
\end{figure}

We present the experimental results in terms of
predictive utility, certified robustness, and
verification efficiency. Tables~\ref{tab:enzymes-t3}--\ref{tab:ppi} report clean
predictive performance and certified rates across
perturbation radii. Figure~\ref{fig:pareto} illustrates the
utility--verifiability trade-off at $\epsilon=0.01$,
while Figure~\ref{fig:runtime} compares per-sample verification
runtime across model families and perturbation scopes.
We additionally examine robustness under structural
perturbations.

\subsection{Predictive Utility and Certified Robustness}
\paragraph{ENZYMES}
On ENZYMES (Table~\ref{tab:enzymes-t3}, Figure~\ref{fig:pareto}a) MLP-KD achieves the highest clean accuracy at $81.7\%$, outperforming GCN and conventional MLP, demonstrating the effectiveness of knowledge distillation for graph-level prediction. However, its certified rate decreases from $77.5\%$ at $\varepsilon{=}0.001$ to $1.7\%$ at $\varepsilon{=}0.01$. GCN similarly exhibits a verification decline, with its certified rate falling from $70.8\%$ to $10.8\%$ over the same radii. Conventional MLP and MLP-Fair retain $37$--$42\%$ verified rates at $\varepsilon{=}0.01$, while SIGN achieves comparable or slightly higher rates of $41.7$--$46.7\%$. However, SIGN's clean accuracy remains below the conventional MLP and the best parameter-matched MLP-Fair baseline. One possible explanation is ENZYMES' small per-graph node count, where more multi-hop operator features $\Phi_k X$ may provide limited benefits. In contrast, the graph-aware advantage of SIGN becomes more apparent on MalNet-Tiny and the node-classification benchmarks under localized perturbations.

\begin{table}[!t]
\centering
\caption{ENZYMES --- clean accuracy and CORA-certified
rate under all-node $\ell_\infty$ feature perturbation.
Verified rates (VR) and clean accuracy in percent;
runtime in seconds.}
\label{tab:enzymes-t3}
\footnotesize
\setlength{\tabcolsep}{1pt}
\resizebox{\columnwidth}{!}{%
\begin{tabular}{lcccccc}
\toprule
Model & Clean Acc & VR@$0.001$ & VR@$0.005$ &
VR@$0.01$ & VR@$0.05$ & rt$_{\mathrm{med}}$ \\
\midrule
GCN              & 75.0 & 70.8 & 45.0 & 10.8 & 0.0 & 6.80 \\
MLP              & 71.7 & 69.2 & 58.3 & 38.3 & 0.8 & 0.15 \\
MLP-Fair $k{=}1$ & 65.8 & 65.8 & 58.3 & 40.8 & 0.0 & 0.16 \\
MLP-Fair $k{=}2$ & 70.8 & 68.3 & 58.3 & 37.5 & 0.8 & 0.15 \\
MLP-Fair $k{=}3$ & 70.0 & 68.3 & 59.2 & 40.8 & 0.8 & 0.15 \\
MLP-Fair $k{=}4$ & 67.5 & 66.7 & 56.7 & 41.7 & 0.8 & 0.16 \\
\midrule
MLP-KD & 81.7 & 77.5 & 50.8 & 1.7 & 0.0 & 0.09 \\
SIGN$(0,1,0)$ & 68.3 & 67.5 & 55.8 & 41.7 & 1.7 & 0.15 \\
SIGN$(2,2,1)$ & 68.3 & 67.5 & 58.3 & 45.0 & 0.0 & 0.15 \\
% SIGN$(0,4,0)$ & 67.5 & 63.3 & 55.8 & 41.7 & 0.0 & 0.14 \\
% SIGN$(3,4,1)$ & 67.5 & 64.2 & 55.0 & 41.7 & 0.0 & 0.14 \\
SIGN$(1,3,1)$ & 66.7 & 65.8 & 57.5 & 46.7 & 0.0 & 0.14 \\
\bottomrule
\end{tabular}
}
\vskip -1ex
\end{table}

\paragraph{MalNet-Tiny}MalNet-Tiny extends our evaluation from the relatively small ENZYMES graphs to larger function-call graphs in a cybersecurity setting. As shown in Table~\ref{tab:malnet}, GCN achieves the highest clean accuracy of 88.0\%, but its certified rate falls to 0\% at $\epsilon = 0.01$, with a median verification runtime of 14.26 seconds per graph. In contrast, SIGN(0,4,1) achieves a comparable accuracy of 87.6\% while certifying 43.5\% of the evaluated graphs, with a median runtime of only 0.21 seconds. Compared with the conventional MLP, SIGN improves clean accuracy by 6.6 percentage points while maintaining a nearly identical certified rate. Knowledge distillation improves MLP accuracy to 86.2\%, but its certified rate drops to 9.0\% at the same perturbation radius. These results indicate that graph feature precomputation offers a favorable utility–verifiability balance on larger graph-classification instances, although certification remains challenging under stronger perturbations.

\paragraph{CiteSeer-PCA}
Tables~\ref{tab:citeseer-pca}(a) and (b) compare the two
feature-perturbation threat models on PCA-reduced CiteSeer.
Under all-node perturbation (Figure~\ref{fig:pareto}b),
no model reaches the sweet spot. MLP-KD achieves the highest
clean accuracy ($75.4\%$), while conventional MLPs retain
higher certified rates at the expense of predictive utility.
SIGN offers competitive accuracy but suffers reduced
certification under this setting. This is partly attributable
to input dimensionality: SIGN's projection-composed network
depends on up to $N\cdot d\approx 106{,}000$ perturbable
features, compared with only $d=32$ for a feature-only MLP
predicting an individual node.

\begin{table}[!h]
\centering
\caption{MalNet-Tiny --- clean accuracy and CORA-certified rate under all-node $\ell_\infty$ feature perturbation. VR and clean accuracy in percent; runtime in seconds.}
\label{tab:malnet}
\footnotesize
\setlength{\tabcolsep}{1pt}
\resizebox{\columnwidth}{!}{%
\begin{tabular}{lcccccc}
\toprule
Model & Clean Acc & VR@0.001 & VR@0.005 & VR@0.01 & VR@0.05 & rt$_{\mathrm{med}}$ \\
\midrule
GCN & 88.0 & 25.0 & 13.5 & 0.0 & 0.0 & 14.259 \\
MLP & 81.0 & 81.0 & 74.5 & 44.5 & 0.0 & 0.160 \\
MLP-Fair $k=1$ & 81.0 & 81.0 & 74.5 & 44.5 & 0.0 & 0.156 \\
MLP-Fair $k=2$ & 82.0 & 80.5 & 71.5 & 48.0 & 0.0 & 0.159 \\
MLP-Fair $k=3$ & 81.8 & 81.5 & 69.5 & 39.0 & 0.0 & 0.161 \\
MLP-Fair $k=4$ & 80.4 & 80.5 & 72.5 & 36.5 & 0.0 & 0.163 \\
\midrule
MLP-KD & 86.2 & 80.0 & 19.0 & 9.0 & 0.0 & 0.196 \\
SIGN(0,4,1) & 87.6 & 82.0 & 63.5 & 43.5 & 0.0 & 0.213 \\
SIGN(1,2,2) & 86.2 & 83.5 & 60.0 & 40.5 & 0.0 & 0.221 \\
SIGN(1,3,1) & 87.4 & 80.5 & 55.0 & 27.0 & 0.0 & 0.215 \\
% SIGN(4,4,2) & 86.4 & 79.5 & 63.0 & 37.0 & 0.0 & 0.445 \\
% SIGN(4,4,3) & 86.6 & 80.0 & 61.0 & 38.5 & 0.0 & 0.518 \\
\bottomrule
\end{tabular}
}
\vskip -1ex
\end{table}

% ===== Table IV: CiteSeer PCA-32 =====
\begin{table}[!h]
\centering
\caption{CiteSeer PCA-32 --- feature-perturbation verification under both threat models. PCA is fit on the training mask only. Clean accuracy and VR in percent; runtime in seconds.}
\vspace{-0.5ex}
\label{tab:citeseer-pca}
\footnotesize
\setlength{\tabcolsep}{0.5pt}
\begin{tabular}{lcccccc}
\toprule
Model & Clean Acc & VR@0.001 & VR@0.005 & VR@0.01 & VR@0.05 & rt$_{\mathrm{med}}$ \\
\midrule
\multicolumn{7}{l}{\textit{(a) Target-node-only perturbation}} \\
GCN & 66.0 & 99.4 & 98.4 & 97.6 & 87.8 & 0.007 \\
MLP & 55.2 & 99.0 & 96.4 & 91.4 & 50.4 & 0.001 \\
MLP-Fair $k{=}1$ & 52.6 & 99.6 & 97.6 & 90.4 & 29.4 & 0.001 \\
MLP-Fair $k{=}2$ & 50.4 & 98.4 & 94.0 & 87.6 & 26.8 & 0.001 \\
MLP-Fair $k{=}3$ & 53.8 & 98.6 & 95.6 & 90.4 & 28.4 & 0.001 \\
MLP-Fair $k{=}4$ & 52.4 & 99.0 & 93.8 & 88.0 & 27.4 & 0.002 \\
\midrule
MLP-KD & 75.4 & 97.8 & 88.4 & 68.6 & 1.2 & 0.002 \\
SIGN(1,2,2) & 71.8 & 100.0 & 98.6 & 96.0 & 78.6 & 0.003 \\
SIGN(2,0,0) & 64.0 & 99.8 & 98.6 & 97.2 & 70.2 & 0.003 \\
SIGN(0,3,0) & 71.2 & 99.6 & 99.0 & 96.8 & 81.4 & 0.003 \\
\midrule
\multicolumn{7}{l}{\textit{(b) All-node perturbation}} \\
GCN & 66.0 & 88.6 & 83.8 & 78.0 & 9.0$^\dagger$ & 0.046 \\
MLP & 55.2 & 99.0 & 96.4 & 91.4 & 50.4 & 0.001 \\
MLP-Fair $k{=}1$ & 52.6 & 99.6 & 97.6 & 90.4 & 29.4 & 0.001 \\
MLP-Fair $k{=}2$ & 50.4 & 98.4 & 94.0 & 87.6 & 26.8 & 0.001 \\
MLP-Fair $k{=}3$ & 53.8 & 98.6 & 95.6 & 90.4 & 28.4 & 0.001 \\
MLP-Fair $k{=}4$ & 52.4 & 99.0 & 93.8 & 88.0 & 27.4 & 0.002 \\
\midrule
MLP-KD & 75.4 & 97.8 & 88.4 & 68.6 & 1.2 & 0.002 \\
SIGN(1,2,2) & 71.8 & 93.6 & 70.8 & 42.8 & 0.0 & 0.016 \\
SIGN(2,0,0) & 64.0 & 95.4 & 70.8 & 42.4 & 0.0 & 0.023 \\
SIGN(0,3,0) & 71.2 & 95.0 & 69.2 & 36.4 & 0.0 & 0.039 \\
\bottomrule
\end{tabular}
%}
\vskip -1.5ex
\end{table}

Under target-node-only perturbation (Figure~\ref{fig:pareto}c),
the uncertainty is restricted to $32$ features, substantially
improving SIGN's certification. SIGN achieves up to $97.2\%$
certified rate at $\varepsilon=0.01$, while maintaining
competitive predictive utility and verification runtime.
Although MLP-KD achieves the highest clean accuracy, SIGN
offers a more favorable balance between predictive utility
and certified robustness under localized perturbations.
Together, these results demonstrate the complementary
strengths of knowledge distillation and graph feature
precomputation, and the critical role of perturbation scope
in determining verification feasibility.
\begin{table}[t]
\centering
\caption{ogbn-products --- feature-perturbation verification under both threat models on the 193 evaluation nodes (GCN: the 10 nodes with the smallest 3-hop neighbourhoods). VR and clean accuracy in percent; runtime in seconds.}
\label{tab:products}
\vspace{-1ex}
\footnotesize
\setlength{\tabcolsep}{0.5pt}
\begin{tabular}{lcccccc}
\toprule
Model & Clean Acc & VR@0.001 & VR@0.005 & VR@0.01 & VR@0.05 & rt$_{\mathrm{med}}$ \\
\midrule
\multicolumn{7}{l}{\textit{(a) Target-node-only perturbation}} \\
GCN & 92.6 & 20.0 & 20.0 & 20.0 & 20.0 & 0.396 \\
MLP & 77.4 & 37.8 & 35.2 & 30.1 & 6.7 & 0.019 \\
MLP-Fair $k{=}1$ & 77.8 & 39.4 & 36.8 & 32.1 & 6.2 & 0.016 \\
MLP-Fair $k{=}2$ & 77.7 & 40.9 & 37.3 & 33.2 & 5.7 & 0.017 \\
MLP-Fair $k{=}3$ & 77.9 & 37.3 & 35.8 & 30.6 & 6.2 & 0.017 \\
MLP-Fair $k{=}4$ & 78.2 & 38.9 & 35.2 & 31.1 & 5.7 & 0.018 \\
\midrule
MLP-KD & 87.0 & 50.3 & 43.5 & 23.8 & 1.0 & 0.037 \\
SIGN(1,2,0) & 92.2 & 57.5 & 57.5 & 57.5 & 31.6 & 0.017 \\
SIGN(2,2,0) & 92.4 & 59.1 & 58.0 & 57.5 & 36.8 & 0.016 \\
SIGN(3,1,0) & 92.2 & 58.0 & 58.0 & 57.0 & 37.8 & 0.016 \\
\midrule
\multicolumn{7}{l}{\textit{(b) All-node perturbation}} \\
GCN & 92.6 & 10.0 & 0.0 & 0.0 & 0.0 & 1.460 \\
MLP & 77.4 & 37.8 & 35.2 & 30.1 & 6.7 & 0.018 \\
MLP-Fair $k{=}1$ & 77.8 & 39.4 & 36.8 & 32.1 & 6.2 & 0.016 \\
MLP-Fair $k{=}2$ & 77.7 & 40.9 & 37.3 & 33.2 & 5.7 & 0.017 \\
MLP-Fair $k{=}3$ & 77.9 & 37.3 & 35.8 & 30.6 & 6.2 & 0.017 \\
MLP-Fair $k{=}4$ & 78.2 & 38.9 & 35.2 & 31.1 & 5.7 & 0.018 \\
\midrule
MLP-KD & 87.0 & 50.3 & 43.5 & 23.8 & 1.0 & 0.038 \\
SIGN(1,2,0) & 92.2 & 54.9 & 16.6 & 1.6 & 0.0 & 0.066 \\
SIGN(2,2,0) & 92.4 & 53.4 & 15.0 & 1.0 & 0.0 & 0.068 \\
SIGN(3,1,0) & 92.2 & 54.4 & 14.0 & 0.5 & 0.0 & 0.068 \\
\bottomrule
\end{tabular}
%}
\vskip -3ex
\end{table}

\paragraph{ogbn-products}
We further evaluate the utility--verifiability trade-off on
ogbn-products, a large-scale product co-purchasing network.
Under target-node-only perturbation (Table~\ref{tab:products}(a)),
SIGN achieves $92.4\%$ accuracy with a $57.5\%$ certified rate
at $\varepsilon=0.01$, substantially outperforming conventional
MLP on both metrics. Knowledge distillation also improves MLP
accuracy from $77.4\%$ to $87.0\%$, although with a lower
certified rate. Under all-node perturbation
(Table~\ref{tab:products}(b)), SIGN's certified rate drops
sharply, further illustrating the impact of perturbation scope.
GCN verification is restricted to $10$ nodes with the smallest
three-hop neighborhoods due to computational constraints, so
its certified rates are not directly comparable with those
evaluated on the full $193$-node subset.

\paragraph{PPI}
The PPI results (Table~\ref{tab:ppi},
Figure~\ref{fig:pareto}d) highlight the challenges of
verifying multi-label node classification. Under all-node
perturbation (Table~\ref{tab:ppi}(b)), GCN verification
is largely infeasible due to numerical errors, while SIGN
fails to certify any evaluated nodes. In contrast, the
structure-agnostic MLP variants retain high certified rates
but achieve substantially lower predictive utility.
The large uncertainty set and multiple output specifications
make this setting particularly challenging for verification.

Under target-node-only perturbation
(Table~\ref{tab:ppi}(a)), SIGN$(4,4,3)$ achieves
$96.3\%$ clean F1 with a $70.6\%$ certified rate at
$\varepsilon=0.01$, while GCN verification remains
largely infeasible. Conventional MLP and MLP-KD maintain
higher certified rates but achieve only around $54\%$ F1.
Unlike the other benchmarks, knowledge distillation
provides limited predictive improvements on PPI.
These results demonstrate SIGN's ability to combine
high predictive utility with meaningful certification
under localized perturbations.

% ===== Table V: PPI =====
\begin{table}[t]
\centering
\caption{PPI --- feature-perturbation verification under both threat models. Clean F1 and VR in percent; runtime in seconds.}
\vspace{-1ex}
\label{tab:ppi}
\footnotesize
\setlength{\tabcolsep}{0.5pt}
%\resizebox{\columnwidth}{!}{%
\begin{tabular}{lcccccc}
\toprule
Model & Clean F1 & VR@0.001 & VR@0.005 & VR@0.01 & VR@0.05 & rt$_{\mathrm{med}}$ \\
\midrule
\multicolumn{7}{l}{\textit{(a) Target-node-only perturbation}} \\
GCN & 81.2 & 1.2 & 1.2 & 1.2 & --- & 0.319 \\
MLP & 54.0 & 99.7 & 99.5 & 98.4 & 12.0 & 0.011 \\
MLP-Fair $k{=}1$ & 53.4 & 99.5 & 98.4 & 96.5 & 11.4 & 0.012 \\
MLP-Fair $k{=}2$ & 53.5 & 100.0 & 99.2 & 98.3 & 14.1 & 0.012 \\
MLP-Fair $k{=}3$ & 53.8 & 99.7 & 99.4 & 97.2 & 10.5 & 0.013 \\
MLP-Fair $k{=}4$ & 54.3 & 100.0 & 98.6 & 97.6 & 10.8 & 0.013 \\
\midrule
MLP-KD & 54.4 & 100.0 & 97.2 & 90.1 & 14.1 & 0.021 \\
SIGN(0,2,2) & 94.7 & 97.4 & 87.0 & 61.8 & 0.4 & 0.045 \\
SIGN(4,2,2) & 96.2 & 98.6 & 90.0 & 70.0 & 0.6 & 0.044 \\
SIGN(4,4,3) & 96.3 & 98.2 & 88.4 & 70.6 & 0.6 & 0.044 \\
\midrule
\multicolumn{7}{l}{\textit{(b) All-node perturbation}} \\
GCN & 81.2 &
\multicolumn{4}{c}{infeasible ($98.8\%$ errors)} & 0.319 \\
MLP & 54.0 & 99.5 & 99.0 & 98.0 & 8.5 & 0.012 \\
MLP-Fair $k{=}1$ & 53.4 & 99.0 & 98.5 & 96.5 & 8.5 & 0.009 \\
MLP-Fair $k{=}2$ & 53.5 & 100.0 & 98.5 & 98.5 & 11.0 & 0.009 \\
MLP-Fair $k{=}3$ & 53.8 & 100.0 & 99.5 & 98.0 & 8.0 & 0.009 \\
MLP-Fair $k{=}4$ & 54.3 & 100.0 & 98.5 & 98.0 & 8.0 & 0.015 \\
\midrule
MLP-KD & 54.4 & 100.0 & 97.0 & 90.0 & 11.5 & 0.021 \\
% SIGN(1,0,0) & 92.0 & 0.0 & 0.0 & 0.0 & 0.0 & 0.293 \\
SIGN(0,2,2) & 94.7 & 0.0 & 0.0 & 0.0 & 0.0 & 0.298 \\
SIGN(4,2,2) & 96.2 & 0.0 & 0.0 & 0.0 & 0.0 & 0.255 \\
SIGN(4,4,3) & 96.3 & 0.0 & 0.0 & 0.0 & 0.0 & 0.297 \\
\bottomrule
\end{tabular}
%}
\vskip -1ex
\end{table}

\begin{table*}[!t]
\centering
\caption{Empirical accuracy under random $\ell_\infty$
feature perturbations across five datasets (micro-F1 for PPI).
Results are reported at $\varepsilon \in
\{0.001, 0.01, 0.05\}$; $\varepsilon=0.005$
is omitted due to nearly identical results.}
\vspace{-1ex}
\label{tab:t2}
\footnotesize
\setlength{\tabcolsep}{2pt}
\renewcommand{\arraystretch}{1.05}
%\resizebox{\textwidth}{!}{%
\begin{tabular}{@{}l*{20}{c}@{}}
\toprule
& \multicolumn{4}{c}{ENZYMES}
& \multicolumn{4}{c}{CiteSeer PCA-32}
& \multicolumn{4}{c}{PPI (F1)}
& \multicolumn{4}{c}{MalNet-Tiny}
& \multicolumn{4}{c}{ogbn-products} \\
\cmidrule(lr){2-5}
\cmidrule(lr){6-9}
\cmidrule(lr){10-13}
\cmidrule(lr){14-17}
\cmidrule(lr){18-21}
Model
& Clean & .001 & .01 & .05
& Clean & .001 & .01 & .05
& Clean & .001 & .01 & .05
& Clean & .001 & .01 & .05
& Clean & .001 & .01 & .05 \\
\midrule
GCN
& 75.0 & 75.0 & 75.0 & 75.0
& 66.5 & 66.5 & 66.6 & 66.5
& 81.5 & 81.5 & 81.5 & 80.9
& 88.0 & 88.0 & 88.0 & 88.0
& 92.6 & 92.6 & 92.6 & 92.6 \\
MLP
& 71.7 & 71.7 & 71.7 & 71.7
& 54.3 & 54.3 & 54.3 & 54.1
& 54.2 & 54.2 & 54.2 & 54.1
& 81.0 & 81.0 & 80.8 & 81.2
& 77.4 & 77.4 & 77.4 & 77.2 \\
MLP-Fair $k=1$
& 65.8 & 65.8 & 66.7 & 66.7
& 54.1 & 54.1 & 54.1 & 54.5
& 53.6 & 53.6 & 53.7 & 53.8
& 81.0 & 81.0 & 80.8 & 81.2
& 77.8 & 77.8 & 77.7 & 77.5 \\
MLP-Fair $k=2$
& 70.8 & 70.8 & 70.8 & 69.2
& 53.9 & 53.9 & 54.2 & 54.2
& 53.6 & 53.6 & 53.6 & 53.6
& 82.0 & 82.0 & 82.0 & 82.0
& 77.7 & 77.7 & 77.7 & 77.6 \\
MLP-Fair $k=3$
& 70.0 & 70.0 & 70.8 & 69.2
& 55.9 & 55.9 & 56.0 & 56.1
& 53.9 & 53.9 & 53.9 & 54.0
& 81.8 & 81.8 & 81.6 & 81.4
& 77.9 & 77.9 & 77.9 & 77.7 \\
MLP-Fair $k=4$
& 67.5 & 67.5 & 69.2 & 68.3
& 52.4 & 52.4 & 52.4 & 51.9
& 54.5 & 54.4 & 54.3 & 54.3
& 80.4 & 80.4 & 80.4 & 80.2
& 78.2 & 78.2 & 78.2 & 78.0 \\
\midrule
MLP-KD
& 81.7 & 80.8 & 80.0 & 80.0
& 71.2 & 71.2 & 71.1 & 70.6
& 54.5 & 54.5 & 54.5 & 54.5
& 86.2 & 86.2 & 86.2 & 85.8
& 87.0 & 87.0 & 87.0 & 86.8 \\
SIGN best (acc)
& 68.3 & 68.3 & 68.3 & 68.3
& 69.6 & 69.5 & 69.5 & 69.4
& 96.3 & 96.3 & 96.3 & 96.1
& 87.6 & 87.6 & 87.6 & 87.4
& 92.4 & 92.4 & 92.4 & 92.4 \\
SIGN best (VR)
& 66.7 & 66.7 & 67.5 & 67.5
& 67.5 & 67.6 & 67.6 & 67.7
& 96.2 & 96.2 & 96.2 & 96.0
& 87.6 & 87.6 & 87.6 & 87.4
& 92.2 & 92.2 & 92.2 & 92.2 \\
\bottomrule
\end{tabular}%
%}
\vskip -1ex
\end{table*}

\begin{table*}[t]
\centering
\caption{Empirical accuracy (ENZYMES, CiteSeer PCA-32, MalNet-Tiny, ogbn-products) and micro-F1 (PPI) under random edge perturbation at fraction $f$. MLP-family models are graph-agnostic and unaffected.}
\vspace{-1ex}
\label{tab:t4}
\footnotesize
\setlength{\tabcolsep}{2.5pt}
\begin{tabular}{@{}l*{20}{c}@{}}
\toprule
& \multicolumn{4}{c}{ENZYMES}
& \multicolumn{4}{c}{CiteSeer PCA-32}
& \multicolumn{4}{c}{PPI (F1)}
& \multicolumn{4}{c}{MalNet-Tiny}
& \multicolumn{4}{c}{ogbn-products} \\
\cmidrule(lr){2-5}
\cmidrule(lr){6-9}
\cmidrule(lr){10-13}
\cmidrule(lr){14-17}
\cmidrule(lr){18-21}
Model & Clean & $0.001$ & $0.01$ & $0.05$
& Clean & $0.001$ & $0.01$ & $0.05$
& Clean & $0.001$ & $0.01$ & $0.05$
& Clean & $0.001$ & $0.01$ & $0.05$
& Clean & $0.001$ & $0.01$ & $0.05$ \\
\midrule
GCN & 75.0 & 73.3 & 73.3 & 73.3 & 66.5 & 66.5 & 66.5 & 66.3 & 81.5 & 81.4 & 81.0 & 78.7 & 88.0 & 86.8 & 88.2 & 83.8 & 92.6 & 92.6 & 92.7 & 92.7 \\
\midrule
SIGN best (acc) & 68.3 & 67.5 & 67.5 & 68.3 & 69.6 & 69.6 & 69.6 & 69.3 & 96.3 & 96.2 & 95.7 & 93.7 & 87.6 & 86.8 & 85.0 & 77.0 & 92.4 & 92.3 & 92.3 & 92.3 \\
SIGN best (VR) & 66.7 & 65.0 & 65.0 & 64.2 & 67.5 & 67.6 & 67.6 & 67.2 & 96.2 & 96.2 & 95.7 & 93.6 & 87.6 & 86.8 & 85.0 & 77.0 & 92.2 & 92.2 & 92.2 & 92.2 \\
\bottomrule
\end{tabular}%
%}
\vskip -2ex
\end{table*}

\subsection{Verification Efficiency and Model Comparisons}

\noindent\textbf{Verification runtime.}
Figure~\ref{fig:runtime} shows that SIGN generally
retains verification efficiency comparable to
%feed-forward 
MLPs while substantially reducing runtime
relative to GCN. The largest improvement occurs on
MalNet-Tiny, where SIGN is approximately $67\times$
faster than GCN. However, verification cost still
depends on perturbation scope, with all-node
perturbations increasing the cost of SIGN's
projection-composed network. These results suggest
 decoupling graph propagation from learned
transformations can substantially improve
verification efficiency, particularly under
localized perturbations.

\noindent\textbf{Parameter matching and knowledge distillation.}
The parameter-matched MLP-Fair baselines generally fail to
reproduce SIGN's predictive gains, indicating that increased
model capacity alone cannot explain the benefits of graph
feature precomputation. Knowledge distillation, however,
substantially improves predictive utility on four of the five
benchmarks. On CiteSeer-PCA, MLP-KD achieves $75.4\%$
accuracy, exceeding both conventional MLP ($55.2\%$) and
SIGN$(1,2,2)$ ($71.8\%$). On ENZYMES, MLP-KD also
outperforms GCN, demonstrating that graph-informed knowledge
can be effectively transferred to a structure-agnostic MLP.
While distillation enhances predictive utility without
introducing message passing, SIGN often achieves stronger
certified robustness at competitive accuracy under localized
perturbations. These findings highlight the complementary
benefits and distinct utility--verifiability trade-offs of
knowledge distillation and graph feature precomputation.

%\vspace{-0.5ex}
\subsection{Robustness Under Empirical and Structural Perturbations}
%\vspace{-0.25ex}
\noindent\textbf{Empirical perturbation utility.} We additionally evaluate empirical predictive utility
under random $\ell_\infty$ feature perturbations
(Table~\ref{tab:t2}) and random edge perturbations
with the minimum spanning tree preserved
(Table~\ref{tab:t4}). Random feature perturbations
generally produce small changes in predictive utility,
while edge perturbations have a larger impact on
some datasets, particularly MalNet-Tiny.
Feature-only MLP variants are unaffected by edge
perturbations since they do not use graph structure
at inference time. These empirical results complement
the formal certification analysis but do not provide
worst-case robustness guarantees.\\

% ===== Table VIII: GCN Edge Verification =====
\begin{table}[t]
\centering
\vskip -2ex
\caption{GCN edge-perturbation verification.
``V''/``U''/``E'' = verified / unknown / error counts;
``Skip'' = subgraphs too small to remove $k$ MST-preserving edges. Sample size counts correctly classified samples; VR $=$ V / sample size, with errors and skips counted as not verified.
}
\label{tab:t5}
\scriptsize
\setlength{\tabcolsep}{1pt}
\begin{tabular}{l c ccc c c c}
\toprule
Dataset & $k$ & V & U & E / Skip &
VR (\%) & rt$_{\mathrm{med}}$ & Sample size \\
\midrule
\multirow{3}{*}{ENZYMES}
& $1$ & $2$ & $1$ & $23$ err & $7.7$ & $1.37$ & $26$ \\
& $3$ & $0$ & $3$ & $23$ err & $0.0$ & $3.64$ & $26$ \\
& $5$ & $0$ & $3$ & $23$ err & $0.0$ & $8.81$ & $26$ \\
\midrule
\multirow{3}{*}{CiteSeer PCA-32}
& $1$ & $73$ & $0$ & $27$ skip & $73.0$ & $0.014$ & $100$ \\
& $3$ & $54$ & $1$ & $45$ skip & $54.0$ & $0.028$ & $100$ \\
& $5$ & $48$ & $1$ & $51$ skip & $48.0$ & $0.056$ & $100$ \\
\midrule
\multirow{3}{*}{CiteSeer raw (target-node scope)}
& $1$ & $31$ & $0$ & $19$ skip & $62.0$ & $0.04$ & $50$ \\
& $3$ & $24$ & $0$ & $26$ skip & $48.0$ & $0.08$ & $50$ \\
& $5$ & $21$ & $0$ & $29$ skip & $42.0$ & $0.22$ & $50$ \\
\midrule
\multirow{3}{*}{MalNet-Tiny}
& $1$ & $12$ & $0$ & $14$ err & $46.2$ & $4.00$ & $26$ \\
& $3$ & $10$ & $0$ & $14$ err / $2$ skip & $38.5$ & $8.50$ & $26$ \\
& $5$ & $9$ & $1$ & $14$ err / $2$ skip & $34.6$ & $8.73$ & $26$ \\
\midrule
\multirow{3}{*}{ogbn-products (target node)}
& $1$ & $2$ & $0$ & $7$ err & $22.2$ & $1.49$ & $9$ \\
& $3$ & $2$ & $0$ & $7$ err & $22.2$ & $2.49$ & $9$ \\
& $5$ & $2$ & $0$ & $7$ err & $22.2$ & $4.89$ & $9$ \\
\midrule
PPI & --- &
\multicolumn{6}{c}{infeasible (subgraphs $>200$ nodes after $3$ hops)} \\
\bottomrule
\end{tabular}
%}
\vskip -4ex
\end{table}

\noindent\textbf{Structural perturbation verification.} Structural verification reveals further scalability
challenges for GNNS.
We evaluate GCN under edge perturbations across all five
datasets (Table~\ref{tab:t5}). CiteSeer-PCA remains
relatively tractable, although certified rates decline
as the number of uncertain edges increases.
In contrast, ENZYMES, MalNet-Tiny, and ogbn-products
experience substantial numerical failures, while
PPI verification is infeasible due to large
extracted subgraphs. These results demonstrate the
computational challenges of certifying GCNs under
structural uncertainty. Since our SIGN verification
assumes fixed graph operators, extending its
certification to structural perturbations remains
an open direction.

\subsection{Summary of Key Findings}

Three key findings emerge from our experiments.
First, knowledge distillation substantially improves
the predictive utility of conventional MLPs on four
of the five benchmarks, although these gains often
come at the expense of certified robustness.
Second, SIGN achieves a favorable utility--verifiability
balance in several settings, retaining efficient
verification while recovering or exceeding GCN's
predictive utility.
Third, verification feasibility depends strongly on
input dimensionality and perturbation scope,
particularly for graph-informed architectures.
SIGN achieves stronger certification under localized
perturbations, while all-node perturbations remain
challenging on high-dimensional graphs.

\section{Related Work}
\label{sec:related}
\subsection{Formal Verification and Certified Robustness of GNNs}
Formal robustness guarantees for GNNs have been studied under both node-feature and structural perturbations. Z\"ugner and G\"unnemann~\cite{zugner2019certifiable} developed certificates for bounded node-attribute perturbations and subsequently extended certification to graph-structure perturbations~\cite{zugner2020certifiable}. GNNCert~\cite{xia2024gnncert} further investigated deterministic certification for graph classification under bounded structural and feature modifications.

More general verification frameworks directly analyze message-passing computations. Hojny et al.~\cite{hojny2024verifying} introduced mixed-integer verification with topology-based bound tightening, while GNNEV~\cite{liu2026exact} developed exact verification through incremental constraint solving. From a reachability perspective, Ladner et al.~\cite{ladner2024formal} employed polynomial zonotopes to verify GCNs with uncertain node features and graph structure. Tumlin et al.~\cite{tumlin2026reachability} extended reachability-based verification to GNNs with both node and edge features using GraphStar sets.

Unlike approaches that primarily improve verification algorithms for message-passing architectures, we investigate whether alternative graph-informed architectures can reduce verification complexity while retaining predictive utility.

\subsection{Decoupled Graph Learning and Feature Precomputation}
Scalable graph learning has explored separating graph propagation from learnable transformations. Simplified Graph Convolution (SGC)~\cite{wu2019simplifying} removes intermediate nonlinearities and reduces graph convolution to fixed propagation followed by classification. SIGN~\cite{frasca2020sign} generalizes this paradigm by precomputing multiscale graph representations using different propagation operators. GAMLP~\cite{zhang2022graph} further introduces adaptive combination of precomputed neighborhood representations.

These methods primarily target predictive performance and computational scalability rather than formal verification. Here, we study SIGN from a verification perspective and compose its fixed feature projection with the downstream MLP, allowing robustness certification to account for perturbations of the original features.

\subsection{Graph Knowledge Distillation into MLPs}
An alternative to explicit graph propagation is to transfer graph-informed knowledge into a feature-only predictor. Graph-less Neural Networks~\cite{zhang2021graph} distill a GNN teacher into an MLP student, removing graph dependencies from student inference. Our study evaluates this distillation-based approach alongside explicit feature precomputation, comparing their predictive utility, certified robustness, and verification cost under a common protocol.
\section{Conclusion}
\label{sec:conclusion}

In this work, we investigated whether graph-informed MLPs can achieve a favorable balance between predictive utility and formal verifiability by comparing knowledge distillation and graph feature precomputation using CORA for verification.

Our main findings are threefold. First, GNN-to-MLP knowledge
distillation substantially improves predictive utility on
four of the five benchmarks, demonstrating that relational
knowledge can be transferred without message passing at
inference time, although these gains often come with
reduced certified robustness. Second, SIGN retains efficient
verification while achieving utility comparable to or above
GCN in several settings. Through exact projection composition,
we enable certification of SIGN against perturbations of
the original node features. Third, comparisons across
perturbation scopes reveal that verification feasibility
depends strongly on input dimensionality: SIGN achieves a
favorable utility--verifiability balance under localized
perturbations, particularly on CiteSeer-PCA, ogbn-products,
and PPI, while all-node perturbations remain challenging
for high-dimensional graphs. Together, these findings
highlight the complementary strengths of knowledge
distillation and graph feature precomputation for
verification-friendly graph learning.

We note the following limitations: 
PCA-32 on CiteSeer
was a feasibility compromise and structural perturbation
verification was evaluated only for GCN, since SIGN's
precomputed operators depend on graph connectivity. Future work includes verification-aware training,
extending SIGN certification to structural perturbations,
and subgraph-local certification to scale beyond PCA on
high-dimensional node features.

% Appendix
\appendices
\begin{table}[t]
\centering
\caption{Training hyperparameters per dataset (patience in units of eval-freq; $h\!\times\!L$ ($p$): width, depth, dropout).}
\vspace{-1ex}
\label{tab:hparams}
\scriptsize
\setlength{\tabcolsep}{2.5pt}
\resizebox{\columnwidth}{!}{%
\begin{tabular}{lccccc}
\toprule
 & ENZYMES & MalNet-Tiny & CiteSeer & ogbn-products & PPI \\
\midrule
Activation                   & $\tanh$        & $\tanh$        & ReLU             & ReLU            & ReLU \\
Batch / loss                 & $256$ / CE     & full / CE      & full / CE        & $50{,}000$ / CE & $2$ graphs / BCE \\
Learning rate                & $3{\times}10^{-3}$ & $3{\times}10^{-3}$ & $10^{-2}$ & $10^{-3}$     & $5{\times}10^{-3}$ \\
Weight decay                 & $0$            & $0$            & $5{\times}10^{-4}$ & $0$           & $0$ \\
Patience $\times$ eval-freq  & $10\!\times\!100$ & $10\!\times\!100$ & $20\!\times\!10$ & $20\!\times\!1$ & $50\!\times\!5$ \\
MLP: $h\!\times\!L$ ($p$)    & $256\!\times\!4$ ($0$) & $256\!\times\!4$ ($0$) & $64\!\times\!2$ ($0.2$) & $512\!\times\!3$ ($0.5$) & $512\!\times\!2$ ($0$) \\
GCN: $h$, conv$+$lin ($p$)   & $128$, $4{+}1$ ($0$) & $128$, $4{+}1$ ($0$) & $64$, $2{+}2$ ($0.5$) & $256$, $2{+}2$ ($0.5$) & $256$, $3{+}1$ ($0$) \\
\bottomrule
\end{tabular}%
}
\vskip -2ex
\end{table}
\section{Training Configurations}
\label{app:training}
We provide the dataset-specific training
configurations used in our experiments, including model
architectures, optimization settings, and early-stopping
parameters. Table~\ref{tab:hparams} summarizes these
settings for reproducibility.

\bibliographystyle{IEEEtran}
\bibliography{references}

@article{frasca2020sign,
  title={Sign: Scalable inception graph neural networks},
  author={Frasca, Fabrizio and Rossi, Emanuele and Eynard, Davide and Chamberlain, Ben and Bronstein, Michael and Monti, Federico},
  journal={arXiv preprint arXiv:2004.11198},
  year={2020}
}

@article{ladner2024formal,
  title={Formal verification of graph convolutional networks with uncertain node features and uncertain graph structure},
  author={Ladner, Tobias and Eichelbeck, Michael and Althoff, Matthias},
  journal={arXiv preprint arXiv:2404.15065},
  year={2024}
}

@article{kipf2016semi,
  title={Semi-supervised classification with graph convolutional networks},
  author={Kipf, Thomas N and Welling, Max},
  journal={arXiv preprint arXiv:1609.02907},
  year={2016}
}

@article{zhang2021graph,
  title={Graph-less neural networks: Teaching old mlps new tricks via distillation},
  author={Zhang, Shichang and Liu, Yozen and Sun, Yizhou and Shah, Neil},
  journal={arXiv preprint arXiv:2110.08727},
  year={2021}
}

@article{hamilton2017inductive,
  title={Inductive representation learning on large graphs},
  author={Hamilton, Will and Ying, Zhitao and Leskovec, Jure},
  journal={Advances in neural information processing systems},
  volume={30},
  year={2017}
}

@article{borgwardt2005protein,
  title={Protein function prediction via graph kernels},
  author={Borgwardt, Karsten M and Ong, Cheng Soon and Sch{\"o}nauer, Stefan and Vishwanathan, SVN and Smola, Alex J and Kriegel, Hans-Peter},
  journal={Bioinformatics},
  volume={21},
  number={suppl\_1},
  pages={i47--i56},
  year={2005},
  publisher={Oxford University Press}
}

@article{freitas2020large,
  title={A large-scale database for graph representation learning},
  author={Freitas, Scott and Dong, Yuxiao and Neil, Joshua and Chau, Duen Horng},
  journal={arXiv preprint arXiv:2011.07682},
  year={2020}
}

@article{sen2008collective,
  title={Collective classification in network data},
  author={Sen, Prithviraj and Namata, Galileo and Bilgic, Mustafa and Getoor, Lise and Gallagher, Brian and Eliassi-Rad, Tina},
  journal={AI magazine},
  volume={29},
  number={3},
  pages={93--106},
  year={2008},
  publisher={Wiley Online Library}
}

@article{hu2020open,
  title={Open graph benchmark: Datasets for machine learning on graphs},
  author={Hu, Weihua and Fey, Matthias and Zitnik, Marinka and Dong, Yuxiao and Ren, Hongyu and Liu, Bowen and Catasta, Michele and Leskovec, Jure},
  journal={Advances in neural information processing systems},
  volume={33},
  pages={22118--22133},
  year={2020}
}

@article{hojny2024verifying,
  title={Verifying message-passing neural networks via topology-based bounds tightening},
  author={Hojny, Christopher and Zhang, Shiqiang and Campos, Juan S and Misener, Ruth},
  journal={arXiv preprint arXiv:2402.13937},
  year={2024}
}

@inproceedings{tumlin2026reachability,
  title={Reachability-Based Formal Verification of Graph Neural Networks with Node and Edge Features},
  author={Tumlin, Anne M and Wooding, Ben and Shao, Zhenxuan and Lopez, Diego Manzanas and Derr, Tyler and Johnson, Taylor T},
  booktitle={International Symposium on AI Verification},
  pages={271--298},
  year={2026},
  organization={Springer}
}

@inproceedings{liu2026exact,
  title={Exact verification of graph neural networks with incremental constraint solving},
  author={Liu, Minghao and Lu, Chia-Hsuan and Kwiatkowska, Marta},
  booktitle={International Symposium on Formal Methods},
  pages={641--662},
  year={2026},
  organization={Springer}
}

@inproceedings{zugner2019certifiable,
  title={Certifiable robustness and robust training for graph convolutional networks},
  author={Z{\"u}gner, Daniel and G{\"u}nnemann, Stephan},
  booktitle={Proceedings of the 25th ACM SIGKDD international conference on knowledge discovery \& data mining},
  pages={246--256},
  year={2019}
}

@inproceedings{zugner2020certifiable,
  title={Certifiable robustness of graph convolutional networks under structure perturbations},
  author={Z{\"u}gner, Daniel and G{\"u}nnemann, Stephan},
  booktitle={Proceedings of the 26th ACM SIGKDD international conference on knowledge discovery \& data mining},
  pages={1656--1665},
  year={2020}
}

@inproceedings{xia2024gnncert,
  title={Gnncert: Deterministic certification of graph neural networks against adversarial perturbations},
  author={Xia, Zaishuo and Yang, Han and Wang, Binghui and Jia, Jinyuan},
  booktitle={International Conference on Learning Representations},
  volume={2024},
  pages={49215--49232},
  year={2024}
}

@inproceedings{wu2019simplifying,
  title={Simplifying graph convolutional networks},
  author={Wu, Felix and Souza, Amauri and Zhang, Tianyi and Fifty, Christopher and Yu, Tao and Weinberger, Kilian},
  booktitle={International conference on machine learning},
  pages={6861--6871},
  year={2019},
  organization={Pmlr}
}

@inproceedings{zhang2022graph,
  title={Graph attention multi-layer perceptron},
  author={Zhang, Wentao and Yin, Ziqi and Sheng, Zeang and Li, Yang and Ouyang, Wen and Li, Xiaosen and Tao, Yangyu and Yang, Zhi and Cui, Bin},
  booktitle={Proceedings of the 28th ACM SIGKDD conference on knowledge discovery and data mining},
  pages={4560--4570},
  year={2022}
}

@article{wu2020comprehensive,
  title={A comprehensive survey on graph neural networks},
  author={Wu, Zonghan and Pan, Shirui and Chen, Fengwen and Long, Guodong and Zhang, Chengqi and Yu, Philip S},
  journal={IEEE transactions on neural networks and learning systems},
  volume={32},
  number={1},
  pages={4--24},
  year={2020},
  publisher={IEEE}
}

@inproceedings{gilmer2017neural,
  title={Neural message passing for quantum chemistry},
  author={Gilmer, Justin and Schoenholz, Samuel S and Riley, Patrick F and Vinyals, Oriol and Dahl, George E},
  booktitle={International conference on machine learning},
  pages={1263--1272},
  year={2017},
  organization={Pmlr}
}

@article{zitnik2018modeling,
  title={Modeling polypharmacy side effects with graph convolutional networks},
  author={Zitnik, Marinka and Agrawal, Monica and Leskovec, Jure},
  journal={Bioinformatics},
  volume={34},
  number={13},
  pages={i457--i466},
  year={2018},
  publisher={Oxford University Press}
}

@inproceedings{katz2017reluplex,
  title={Reluplex: An efficient SMT solver for verifying deep neural networks},
  author={Katz, Guy and Barrett, Clark and Dill, David L and Julian, Kyle and Kochenderfer, Mykel J},
  booktitle={International conference on computer aided verification},
  pages={97--117},
  year={2017},
  organization={Springer}
}

% \vspace{12pt}
% \color{red}
% IEEE conference templates contain guidance text for composing and formatting conference papers. Please ensure that all template text is removed from your conference paper prior to submission to the conference. Failure to remove the template text from your paper may result in your paper not being published.

\end{document}